\documentclass[man,12pt,letterpaper,floatsintext]{apa7}
\usepackage[american]{babel}
\usepackage{csquotes}
\usepackage[style=apa,backend=biber]{biblatex}
\usepackage[T1]{fontenc}
\usepackage{amsmath,amssymb,booktabs,graphicx,multirow,xurl}
\usepackage{placeins,setspace,float,needspace}
\usepackage{ragged2e}
\newcommand{\fpos}{F_{1,+}}
\newcommand{\ppos}{P_{+}}
\newcommand{\AP}{\mathrm{AP}}
\newcommand{\PaperTitle}{Fusing Audio--Text Models with Large Language Models for Multimodal Depression Screening}
\newcommand{\PaperAuthors}{%
  Yuan Zhou\textsuperscript{1}\quad
  Changsong Liu\textsuperscript{2}\quad
  Jinhan Zou\textsuperscript{3}\\
  Minggui Huang\textsuperscript{1}\quad
  Jinghui Qin\textsuperscript{4}\quad
  Rumin Zhang\textsuperscript{5}}
\newcommand{\PaperDetails}{%
  \textsuperscript{1}Guangdong Shuye Intelligent Technology Co., Ltd.\\
  \textsuperscript{2}University of Toronto\\
  \textsuperscript{3}International Department, Affiliated High School of South China Normal University\\
  \textsuperscript{4}Guangdong University of Technology\\
  \textsuperscript{5}Ningbo Institute of Digital Twin, Eastern Institute of Technology, Ningbo, China\par
  \smallskip
  \texttt{zhouy\_4w@163.com}\quad\texttt{changsong.liu@mail.utoronto.ca}\\
  \texttt{zoujh.harry2025@gdhfi.com}\quad\texttt{huangmg@gdshuyeit.com}\\
  \texttt{qinjinghui@gdut.edu.cn}\quad\texttt{rzhang01@idt.eitech.edu.cn}\par}
\title{\PaperTitle}
\shorttitle{Multimodal Depression Screening}
\author{\PaperAuthors}
\affiliation{}
\newcommand{\PaperAbstract}{Adolescent depression is a major public-health concern, yet timely screening remains difficult to provide at scale. In China, school-based studies have reported substantial rates of depressive symptoms, making accessible assessment particularly important. Speech-based screening offers an opportunity to examine both what adolescents say and how they say it. We investigate whether combining Mental-Perceiver with Qwen improves adolescent depression screening. Using the depression subset of MMPsy, we evaluate Mental-Perceiver ensembles at the participant level, compare their predictions with few-shot and fine-tuned versions of Qwen, and combine the two using a small score-level classifier. On 425 held-out participants, the audio--text Mental-Perceiver model obtains average precision (AP) of .57, a fine-tuned LLM obtains .63, and their fusion reaches .69. Paired tests previously reported for this configuration found AP improvements over both components. Fixed-recall analysis further shows that acoustic evidence is most useful at particular operating points. These results support combining complementary predictions for questionnaire-based screening, rather than treating either model as a clinical diagnostic system.}
\abstract{\PaperAbstract}
\begin{document}
\justifying
\setlength{\parindent}{0.5in}
\begingroup
\setlength{\parskip}{0pt}
\setlength{\parindent}{0pt}
\begin{spacing}{1.1}
{\centering\large\bfseries \PaperTitle\par}
\medskip
{\centering \PaperAuthors\par
\smallskip
\footnotesize\PaperDetails\par}
\bigskip
{\centering\bfseries Abstract\par}
\smallskip
\noindent\PaperAbstract\par
\end{spacing}
\endgroup
\vspace{1\baselineskip}

Depression during adolescence can affect education, relationships, and well-being beyond adolescence. The World Health Organization estimates that one in seven people aged 10--19 experiences a mental disorder, with depression among the leading causes of illness and disability in this age group \parencite{who2025adolescent}. Evidence from China points to a comparable need for attention, although symptom estimates depend on the population and instrument. A survey of 6,618 adolescents in Guangzhou found that 15.19\% scored at least 10 on the PHQ-9 \parencite{li2025guangzhou}; another Chinese school study reported 22.34\% before school closures and 14.86\% during closures using the same threshold \parencite{qu2022school}. A national meta-analysis estimated 26.17\% across heterogeneous measures and settings \parencite{zhou2024prevalence}. These are \emph{screen-positive proportions}, not rates of clinically diagnosed major depressive disorder.

Early identification matters because a positive screen can prompt further assessment and support. The US Preventive Services Task Force recommends screening adolescents aged 12--18 for major depression, provided there are adequate systems for diagnosis, treatment, and follow-up \parencite{uspstf2022}. In practice, repeated questionnaires and professional interviews require time and trained personnel, while young people may have limited opportunities to seek help. Automated assessment of existing conversational and speech material may help triage cases for human review; it cannot replace that review. To be useful for such a purpose, however, a system must attend to missed positives, not merely overall accuracy.

Recent work has studied depression-related cues in speech, language, and multimodal behaviour \parencite{cummins2015review,baltrusaitis2019survey,li2025audio_review}. Mental-Perceiver \parencite{qin2025mentalperceiver} introduced a Mandarin adolescent interview corpus, MMPsy, and a task-specific audio--text network. The published results used 60-second interview segments. Yet a school-based screening decision concerns the participant, whose interview may include several segments. In parallel, large language models (LLMs) can interpret extended dialogue and can be adapted with examples or supervised fine-tuning, but do not ordinarily hear the original speech.

We study how these approaches compare when decisions are evaluated at the participant level. Specifically, we (1) reproduce Mental-Perceiver's audio, text, and combined branches with validation-selected deep ensembles and aggregate their segment scores for each participant; (2) compare them with Qwen applied to transcripts before and after fine-tuning; and (3) test whether a simple score fusion improves ranking and precision under recall constraints. Our main claim is deliberately narrower than a claim of diagnosis: different models offer complementary screening evidence, and the usefulness of that evidence depends on how performance is measured.

\section{Related Work}

\subsection{Interview Corpora and Screening Targets}

The Distress Analysis Interview Corpus includes interviews conducted by people and virtual agents \parencite{gratch2014daic}. In DAIC-WOZ, a human operator controls the virtual interviewer. The extended corpus, E-DAIC, also includes interviews conducted by an autonomous agent. These benchmarks pair interview data with PHQ-8 scores \parencite{ringeval2019avec,uscEdaic}. The interviewer, questionnaire, and unit of analysis all affect what a reported prediction represents.

Other corpora connect recordings to different kinds of evidence. \textcite{cao2025pdch} released PDCH, which pairs speech and transcripts from 100 consultations at Beijing Anding Hospital with clinician-rated HAMD-17 assessments. MMPsy instead pairs school-based interviews in Mandarin with adolescents' questionnaire responses \parencite{qin2025mentalperceiver}. We use a PHQ-9 threshold for each participant. The resulting scores describe agreement with self-reported symptoms, so we do not compare their numerical values directly with results for clinician ratings or other questionnaires.

\subsection{Speech, Text, and Interview Representations}

Prosody, speaking rate, voice quality, and linguistic content can each carry information about depressive symptoms \parencite{cummins2015review,li2025audio_review}. Research on multimodal learning highlights the difficulty of aligning signals recorded at different time scales and identifying which input contributes to a gain \parencite{baltrusaitis2019survey,ai2025multimodal_review}. DepAudioNet models audio directly \parencite{ma2016depaudionet}. Other approaches model interview sequences jointly, combine acoustic and textual representations, or incorporate facial expressions alongside spoken language and LLM features \parencite{alhanai2018interviews,shen2022eatd,haque2018severity,sadeghi2024multimodal}. IntervoxNet and Mental-Perceiver both learn from interview audio and text \parencite{ding2024intervoxnet,qin2025mentalperceiver}. We use Mental-Perceiver because its three input configurations allow us to compare audio, text, and their combination on the same participant split.

\subsection{Language Models for Depression Assessment}

Early work predicted depression-related outcomes from social media \parencite{dechoudhury2013predicting,coppersmith2015clpsych}. Subsequent studies developed domain-adapted encoders such as MentalBERT and instruction-tuned models such as MentaLLaMA \parencite{ji2022mentalbert,yang2024mentallama}. CLPsych studies have explored symptom-oriented summaries and explanations for predictions from social media \parencite{aragon2024bdi,wang2024explainable}. Interview transcripts preserve a different structure: the question that elicited a response can change how the answer should be interpreted. SEGA represents structural relations in clinical interviews \parencite{chen2024sega}, and recent studies evaluate automated screening and interpretable symptom assessment with LLMs \parencite{teferra2025screening,lee2026interpretable}. Few-shot prompting provides a way to specify the task through examples \parencite{brown2020fewshot}, although reliability and clinical validation remain concerns \parencite{guo2024llm}.

\subsection{Where Speech Enters the Prediction}

On DAIC-WOZ, \textcite{zhang2024landmarks} encoded acoustic landmarks alongside the transcript so that the language model could use speech events during prediction. SpeechT-RAG uses speech timing to retrieve examples and estimate confidence, and improved detection over text-based retrieval on DAIC-WOZ \parencite{zhang2025speechtrag}. Both approaches use speech to shape the input to the LLM. In our comparison, Qwen receives only text and the set of examples is fixed. Speech can affect the final prediction through a separately estimated Mental-Perceiver score.

\textcite{jin2026screening} also used MMPsy. After screening for data quality, they retained 1,275 students aged 12--16. They combined LLM estimates of symptom severity with other text features and emotion features derived from audio. The combined features yielded lower prediction errors than either modality alone. We use the 4,247-participant depression split of MMPsy. Holding the Qwen score fixed, we vary which Mental-Perceiver score enters the fusion model and compare precision at five minimum recall levels.

A complementary result comes from \textcite{emden2026monitoring}, who predicted Beck Depression Inventory scores from 3,151 smartphone voice diaries contributed by 284 German-speaking adults. Stacking two transcript models, multilingual-E5 and Qwen3-8B, reduced mean absolute error from 4.65 for Qwen3-8B alone to 4.37. Audio embeddings added little. Their outcome was continuous symptom severity. Our participant-level comparison tests whether a similar advantage for text-only fusion in overall ranking persists when a screening programme requires higher recall.

\section{Models and Evaluation}
\subsection{Data and Participant-Level Prediction}

We use the depression subset of MMPsy \parencite{qin2025mentalperceiver}. Each participant completed an automated spoken interview and the PHQ-9 \parencite{kroenke2001phq}. The designated splits contain 3,397 training, 425 validation, and 425 test participants, for a total of 4,247. We define a positive screen as a PHQ-9 total of at least 10. The test set contains 86 positive (20.2\%) and 339 negative (79.8\%) screens. We train the component models on the training split and use validation data for model selection, fusion, and threshold selection. Each test participant contributes one observation to each evaluation.

\subsection{Mental-Perceiver}

We use the released Mental-Perceiver (MP) configurations for audio alone, text alone, and audio with text \parencite{qin2025mentalperceiver}. We divide each interview into 60-second windows with a 10-second overlap. During training, each window inherits its participant's label. At evaluation, we average scores across independently trained ensemble members to reduce variation from initialization and training order \parencite{lakshminarayanan2017deep}. We then average across windows so that longer interviews carry no extra weight in the evaluation.

For participant $i$, the score for a given configuration is
\begin{equation}
s_i = \frac{1}{m_i}\sum_{j=1}^{m_i}
      \frac{1}{k}\sum_{r=1}^{k} p_{ijr}.
\label{eq:mp_average}
\end{equation}
Here, $m_i$ is the number of segments for participant $i$, and $p_{ijr}$ is the positive-class score assigned by ensemble member $r$ to segment $j$ of that participant. We selected $k=3$ on the validation set and used this ensemble size for all three configurations.

\subsection{Transcript-Based Screening With Qwen}

We evaluated a locally deployed, quantized Qwen3.6-35B-A3B model in a few-shot condition (Qwen base) and after supervised fine-tuning (Qwen SFT) with low-rank adaptation (LoRA) \parencite{hu2022lora}. For fine-tuning, we paired interview transcripts from the MMPsy training split with binary labels derived from the PHQ-9 threshold and severity scores normalized by dividing the PHQ-9 total by 27.

Qwen received the interview questions and automatically transcribed answers for one participant at a time. The prompt included screening criteria and a fixed set of 40 training examples, 20 positive and 20 negative. The examples balance the two classes, while the instructions describe a lower prior proportion of positive screens. Appendix~\ref{app:prompt} gives the translated rubric, input limits, and output format. Qwen had no access to audio.

The model returned a direct binary judgment and a severity estimate called \emph{degree} in the prompt. The latter estimates the participant's PHQ-9 score on a scale from 0 to 1. It measures estimated symptom severity, not the model's confidence or a calibrated probability of a positive screen. We used degree for ranking, threshold-based classification, and fusion. Qwen produced the binary judgment directly from the rubric. We did not derive it by thresholding degree. Appendix~\ref{app:ablate} reports both the direct judgments and an experiment replacing degree with the binary judgment in fusion.

\subsection{Score Fusion and Evaluation}

Let $s_i$ denote the score in Equation~\eqref{eq:mp_average} and $d_i$ the severity estimate from Qwen SFT. We fitted a separate logistic regression for each MP configuration on the 425 validation participants. The predictors were $\mathbf{x}_i=[1,s_i,d_i,s_id_i]^\top$, giving the fused score
\begin{equation}
\widehat p_i=\sigma(\boldsymbol\beta^\top\mathbf{x}_i),\qquad
\sigma(z)=\frac{1}{1+e^{-z}}.
\label{eq:fusion}
\end{equation}
The product term allows the association between the Qwen score and the fitted log odds to vary with the MP score. We selected the classification threshold that maximized positive-class $F_1$ on validation data and fixed both coefficients and threshold before test evaluation. Appendix~\ref{app:settings} describes the available fitting records and their limitations.

We report sensitivity (recall), specificity, unweighted average recall (UAR, the mean of sensitivity and specificity), positive-class precision and $F_1$, and AP. With approximately one positive screen per five test participants, precision helps quantify how many flagged students meet the screening criterion \parencite{saito2015pr}. We compute AP as the sum of precision values weighted by the corresponding increments in recall, keeping tied scores together and using no trapezoidal interpolation.

For a minimum recall $r$, we also report $P_{\geq r}=\max_{t:\,R(t)\geq r}P(t)$, where $P(t)$ and $R(t)$ are precision and recall at threshold $t$. For example, $P_{\geq .80}=.511$ means that the highest observed precision among thresholds reaching at least 80\% recall was .511. Each system may attain a different recall above that minimum. These retrospective comparisons describe the test curves. A prospective evaluation would select thresholds on separate data and measure the recall actually achieved.

\section{Results}
\subsection{Individual Models and Their Fusion}
Table~\ref{tab:main} gives the participant-level results. The text-only Mental-Perceiver model has much higher AP than the audio-only model (.56 versus .34). Combining text with audio increases sensitivity from .66 to .73, with a smaller improvement in AP (.56 to .57). Audio thus provides some additional evidence, even though audio alone is a weaker classifier. For Qwen, fine-tuning improves AP from .59 to .63; the base model attains higher precision at its chosen operating point, but misses more positive screens.

\begin{table}[H]
\caption{Test Results for 425 Participants}
\label{tab:main}
\centering
\small\setlength{\tabcolsep}{4pt}
\begin{tabular*}{\linewidth}{@{\extracolsep{\fill}}lrrrrrr}
\toprule
System & UAR & Spec. & Sens. & $\ppos$ & $\fpos$ & AP \\
\midrule
\multicolumn{7}{l}{\textit{Mental-Perceiver deep ensemble ($k=3$)}}\\
MP Audio & .59 & .62 & .56 & .27 & .36 & .34 \\
MP Text & .76 & .85 & .66 & .53 & .59 & .56 \\
MP Text+Audio & .78 & .82 & .73 & .51 & .60 & .57 \\
\addlinespace[1pt]
\multicolumn{7}{l}{\textit{Qwen degree scores}}\\
Qwen base & .72 & \textbf{.95} & .49 & \textbf{.71} & .58 & .59 \\
Qwen SFT & .78 & .91 & .64 & .65 & .64 & .63 \\
\addlinespace[1pt]
\multicolumn{7}{l}{\textit{Mental-Perceiver + Qwen SFT degree; LR fusion}}\\
MP Audio + SFT & .78 & .89 & .67 & .62 & .64 & .67 \\
MP Text + SFT & .76 & .91 & .60 & .64 & .62 & \textbf{.70} \\
MP Text+Audio + SFT & \textbf{.81} & .86 & \textbf{.76} & .57 & \textbf{.65} & .69 \\
\bottomrule
\end{tabular*}
\par\smallskip
\begin{minipage}{\linewidth}
\raggedright\small Classification thresholds are selected on validation; AP uses continuous scores. Bold values mark column maxima. 
\end{minipage}
\end{table}

With multimodal Mental-Perceiver and Qwen SFT, fusion raises AP from .57 and .63 to .69. Earlier paired tests of this \emph{specific frozen comparison} found improvements over Mental-Perceiver ($\Delta\AP=.12$, 95\% CI [.05,.18], stratified bootstrap $p=.001$; paired permutation $p=.0003$) and over the LLM ($\Delta\AP=.06$, 95\% CI [.01,.11], bootstrap $p=.025$; permutation $p=.016$). Each test used 10,000 participant-paired iterations. Relative to Mental-Perceiver, positive-class $F_1$ increased by .05 ($p=.011$) without a significant sensitivity change ($p=.55$). Relative to Qwen SFT, sensitivity rose by .12 ($p<.001$), with no significant $F_1$ change ($p=.82$). These tests support complementarity for that fusion configuration; they do not establish significant gains for every model pairing.

\subsection{Precision With a Recall Requirement}
Table~\ref{tab:recall} shows a different aspect of performance. The best model depends on the required recall. MP Text+Audio combined with SFT has the highest precision at $R\geq .7$ and $.8$, whereas MP Text + SFT leads at $.5$ and $.9$. Thus the multimodal variant need not achieve the highest AP to be useful in a screening regime that places more weight on recall.

\begin{table}[H]
\caption{Best Observed Precision at Each Minimum Recall Level}
\label{tab:recall}
\centering
\small\setlength{\tabcolsep}{4pt}
\begin{tabular*}{\linewidth}{@{\extracolsep{\fill}}lrrrrr}
\toprule
System & $R\geq .5$ & $R\geq .6$ & $R\geq .7$ & $R\geq .8$ & $R\geq .9$ \\
\midrule
\multicolumn{6}{l}{\textit{Mental-Perceiver deep ensemble ($k=3$)}}\\
MP Audio & .321 & .281 & .247 & .238 & .228 \\
MP Text & .600 & .545 & .473 & .461 & .308 \\
MP Text+Audio & .623 & .566 & .540 & .504 & .338 \\
\addlinespace[1pt]
\multicolumn{6}{l}{\textit{Qwen degree scores}}\\
Qwen base & .703 & .604 & .484 & .330 & .204 \\
Qwen SFT & .667 & .647 & .269 & .269 & .269 \\
\addlinespace[1pt]
\multicolumn{6}{l}{\textit{Mental-Perceiver + Qwen SFT degree; LR fusion}}\\
MP Audio + SFT & .683 & \textbf{.659} & .592 & .383 & .310 \\
MP Text + SFT & \textbf{.705} & .642 & .554 & .468 & \textbf{.354} \\
MP Text+Audio + SFT & .667 & .602 & \textbf{.598} & \textbf{.511} & .347 \\
\bottomrule
\end{tabular*}
\par\smallskip
\begin{minipage}{\linewidth}
\raggedright\small\textit{Note.} Best observed precision at or above the indicated recall (no interpolation). Values come from archived PR curves; their score freeze differs slightly from the rounded, previously significance-tested results in Table~\ref{tab:main}. These comparisons are descriptive, not validation-fixed deployment estimates.
\end{minipage}
\end{table}

One revealing case is MP Audio + SFT. Its UAR (.78) and positive $F_1$ (.64) are unchanged from the LLM alone to two decimal places, but AP improves from .63 to .67; at $R\geq.8$, precision increases from .269 to .383. The gain is therefore principally in ranking, not in turning the weak acoustic model into a strong standalone classifier. Inspection of the interaction-based LR suggested a gating-like relation: low acoustic scores tend to suppress positive predictions, while higher acoustic scores leave greater influence to the LLM degree. This is a description of fitted behaviour, not proof of a causal acoustic mechanism. A second observation concerns Qwen SFT: 189 participants share degree .15, producing a large recall jump and the repeated .269 precision at $R\geq.7,.8,.9$ (Appendix~\ref{app:curves}).

\Needspace{15\baselineskip}
\section{Conclusion}
Our experiments address a practical question: does combining Mental-Perceiver and Qwen improve screening compared with using either model alone? On MMPsy, neither source of evidence dominates across metrics. Mental-Perceiver retains information about how participants speak; the fine-tuned LLM provides a strong transcript-based assessment. A small validation-fitted fusion improves ranking over either component in the statistically tested comparison, while the preferred modality combination varies with the recall requirement. These findings motivate screening systems that combine scores from Mental-Perceiver and Qwen, subject to human oversight. A higher recall requirement also raises the number of referrals for follow-up; precision determines what share of those referrals meet the questionnaire criterion. Threshold selection is therefore a practical screening decision, not simply a model-ranking exercise. Future work should test multimodal LLMs and encoders that process entire interviews, examine score calibration and acoustic interpretability, and validate other psychological dimensions and populations before any use in practice.

\section*{Use of Generative AI}
The authors used ChatGPT (OpenAI) to search the literature, draft and revise parts of the literature review and methods description, format the manuscript in \LaTeX{}, and plot the Qwen precision--recall curves.

\clearpage
\printbibliography
\appendix
\section{Assessment Prompt and Execution}\label{app:prompt}
\subsection{English Translation of the Assessment Instructions}
The following is a faithful translation of the screening rubric used in the original Chinese-language inference script. The model saw the Chinese original, not this translation. The target is a PHQ-9-positive \emph{screen}, not a diagnosis. Original prompts contain no clinical validation or calibrated probability instruction.

\begin{quote}\small
\textbf{System instruction:} You are a strict, cautious mental-health screening assessor responsible for evaluating a student's risk in the depression dimension. You can only see the text record of the student's responses (the original interview questions and speech-recognized answers); you cannot hear the audio. The automatic speech recognition output may contain minor transcription errors or homophones, which you should interpret according to their meaning. You must adhere strictly to the criteria provided and must not loosen or tighten the criteria according to personal impressions.

\smallskip
\textbf{Focus:} Identify whether the student shows appreciable risk of depression, with particular attention to low mood, loss of interest, hopelessness, lack of energy, diminished self-evaluation, and impaired daily functioning (including tendencies toward self-harm or suicide). A brief, situation-specific period of low mood alone is insufficient for a positive binary judgment.

\smallskip
\textbf{Binary = 0:} Assessed as ``relatively low,'' ``low,'' or ``none'' or below: the student shows only mild, short-lived depressed mood (lasting less than one week), or the conversation contains no report of depressive manifestations and no obvious discouragement or low mood.

\smallskip
\textbf{Binary = 1:} Assessed as ``relatively high'' or ``high'' or above: the student shows a comparatively marked depressive tendency without self-harm or suicidal tendencies, with effects on everyday study, work, or life (``relatively high''); or more severe indications, potentially including self-harm or suicidal tendencies, impaired social functioning, or persistence for more than two weeks (``high'').

\smallskip
\textbf{Degree:} The degree indicates severity on the depression dimension. It represents the student's estimated questionnaire total on a 0--27 scale normalized to $[0,1]$: 0 corresponds to the lowest score (no depressive manifestations), 1 to the highest score (most severe), and intermediate values scale proportionally. Estimate where the student's questionnaire score might fall based on evidence in the text.

\smallskip
\textbf{Prior:} In a prior large-scale evaluation of this dimension, the proportion screened positive was approximately 20.1\%, compared with 79.9\% screened negative. Most participants are in the normal- or low-risk group. While making judgments on the basis of the textual evidence, take into account that positives form a minority in this dimension.
\end{quote}

\subsection{Assembly and Format}
Each few-shot example includes the ground-truth binary outcome and degree formatted to two decimal places, followed by its available interview questions and ASR answers. The 40 examples (20 positive, then 20 negative) precede the target participant. Responses are capped at 300 characters per question, few-shot transcripts at 1,500 characters per example, and the target interview at 4,000 characters in total. The output instruction asks for a single JSON object with distinct fields: \texttt{\{"binary": 0 or 1, "degree": a value in [0,1]\}}. The binary output is judged against the verbal criteria; it is not defined by simply applying a .5 threshold to degree. The example archive lacks persistent participant IDs, preventing independent identity-level verification of split disjointness from that file alone.

\FloatBarrier

\section{Additional Experimental Details}\label{app:settings}
\begin{spacing}{1.15}
\subsection{Mental-Perceiver Ensembles}
We adopt the Mental-Perceiver audio, text, and audio--text architectures of \textcite{qin2025mentalperceiver}. Training examples retain the original overlapping 60-second windows, while predictions are averaged across windows and across $k=3$ independently trained runs for each participant. Ensemble size was selected on validation. The published paper used segment-level evaluation; we report participant-level screening decisions.

\subsection{LLM and Supervised Adaptation}
We fine-tuned Qwen3.6-35B-A3B in bfloat16 using the \texttt{ms-swift} framework. We converted the MMPsy training split into instruction--response pairs and applied LoRA to all linear layers with rank 8, $\alpha=32$, and zero dropout. We trained for one epoch with a learning rate of $10^{-4}$, a maximum training sequence length of 1,024 tokens, and an effective batch size of 8.

After training, we merged the LoRA weights into the base model. We deployed both the base and fine-tuned models locally with 4-bit AWQ quantization and set the decoding temperature to 0. Both models received the same 40 labeled examples and the target participant's transcribed interview (Appendix~\ref{app:prompt}). The degree score estimates PHQ-9 severity. Appendix~\ref{app:ablate} reports the model's separate binary judgments.

\subsection{Logistic Regression and Threshold Selection}
We fitted a separate logistic regression on $[1,s,d,sd]$ for each Mental-Perceiver score $s$ and the Qwen SFT degree $d$. The available fitting records do not specify the regularization setting or solver. The thresholds that maximized validation $F_1$ were .1830 for Audio + SFT, .3845 for Text + SFT, and .2261 for Text+Audio + SFT.

\subsection{Evaluation Conventions}
We computed UAR as the mean of sensitivity and specificity and AP as the sum of precision values weighted by increments in recall. For each minimum recall, we selected the highest observed precision among eligible thresholds, keeping tied scores together. The paired tests apply only to the predictions used for Table~\ref{tab:main}. The archived curves underlying Table~\ref{tab:recall} come from a different set of scores and support descriptive comparisons only.
\end{spacing}
\FloatBarrier

\section{Binary Judgments and Fusion Ablation}\label{app:ablate}
The main text uses severity \emph{degree} as the LLM score. The LLM's own binary decision supplies another operating point, whereas replacing degree with binary within fusion removes within-class ordering. The resulting logistic regression still outputs a continuous score, so AP remains defined for binary-input fusion.
\begin{table}[H]
\caption{Direct Binary Judgments}
\label{tab:native_binary}
\centering\small\setlength{\tabcolsep}{4pt}
\begin{tabular*}{\linewidth}{@{\extracolsep{\fill}}lrrrrr}\toprule
Native LLM binary & UAR & Spec. & Sens. & $P_+$ & $F_{1,+}$ \\\midrule
Qwen base & .73 & .94 & .52 & .70 & .60\\
Qwen SFT & .74 & .93 & .56 & .67 & .61\\\bottomrule
\end{tabular*}
\par\smallskip
\begin{minipage}{\linewidth}
\raggedright\small\textit{Note.} Direct binary judgments, not a .5 threshold on degree. Values rounded from the experiment records.
\end{minipage}
\end{table}

\begin{table}[H]
\caption{Degree and Binary Inputs to Logistic Regression Fusion}
\label{tab:binary_fusion}
\centering\small\setlength{\tabcolsep}{4pt}
\begin{tabular*}{\linewidth}{@{\extracolsep{\fill}}llrrrr}\toprule
MP branch & LLM input & AP & $P@.7$ & $P@.8$ & $P@.9$\\\midrule
Audio & degree & .664 & .592 & .383 & .310\\
Audio & binary & .576 & .560 & .325 & .262\\
Text & degree & .693 & .554 & .468 & .354\\
Text & binary & .649 & .553 & .467 & .320\\
Text+Audio & degree & .684 & .598 & .511 & .347\\
Text+Audio & binary & .648 & .581 & .511 & .338\\\bottomrule
\end{tabular*}
\par\smallskip
\begin{minipage}{\linewidth}
\raggedright\small\textit{Note.} SFT degree and native-binary inputs to the three validation-trained LR fusions. All values derive from exported PR curves; $P@r$ denotes precision at recall at least $r$.
\end{minipage}
\end{table}

The AP gains for degree-based input are .088 for Audio, .043 for Text, and .035 for Text+Audio in these curve exports. This demonstrates the descriptive value of retaining graded severity, but the table alone does not provide a statistical test of the ablation differences.

\Needspace{17\baselineskip}
\begin{table}[H]
\caption{Classification Metrics for Binary-Input Fusion}
\label{tab:hardbinary_operating}
\centering\small\setlength{\tabcolsep}{4pt}
\begin{tabular*}{\linewidth}{@{\extracolsep{\fill}}lrrrrrr}\toprule
Hard-binary LR fusion & UAR & Spec. & Sens. & $P_+$ & $F_{1,+}$ & AP \\\midrule
Audio + SFT & .74 & .93 & .55 & .67 & .60 & .58\\
Text + SFT & .75 & .89 & .60 & .58 & .59 & .65\\
Text+Audio + SFT & .80 & .85 & .74 & .56 & .64 & .65\\\bottomrule
\end{tabular*}
\par\smallskip
\begin{minipage}{\linewidth}
\raggedright\small\textit{Note.} Previously reported hard-binary-input LR classification metrics at their validation-selected operating points, rounded to two decimals; this table reflects the historical classification freeze.
\end{minipage}
\end{table}

\begin{table}[H]
\caption{Precision at Fixed Recall for Binary-Input Fusion}
\label{tab:hardbinary_recall}
\centering\small\setlength{\tabcolsep}{4pt}
\begin{tabular*}{\linewidth}{@{\extracolsep{\fill}}lrrrrr}\toprule
Hard-binary fusion & $R\geq .5$ & $.6$ & $.7$ & $.8$ & $.9$\\\midrule
Audio + SFT & .676 & .651 & .560 & .325 & .262\\
Text + SFT & .611 & .591 & .553 & .467 & .320\\
Text+Audio + SFT & .611 & .596 & .581 & .511 & .338\\\bottomrule
\end{tabular*}
\par\smallskip
\begin{minipage}{\linewidth}
\raggedright\small\textit{Note.} Fixed-recall precision for the binary-input LR ablation, directly extracted from observed test PR thresholds; no interpolation.
\end{minipage}
\end{table}

\FloatBarrier

\section{Precision--Recall Curves}\label{app:curves}
\begin{figure}[H]
\caption{Participant-Level Precision–Recall Curves}
\label{fig:four_pr}
\centering\singlespacing
\begin{minipage}[t]{.49\textwidth}\centering
\includegraphics[width=.94\linewidth]{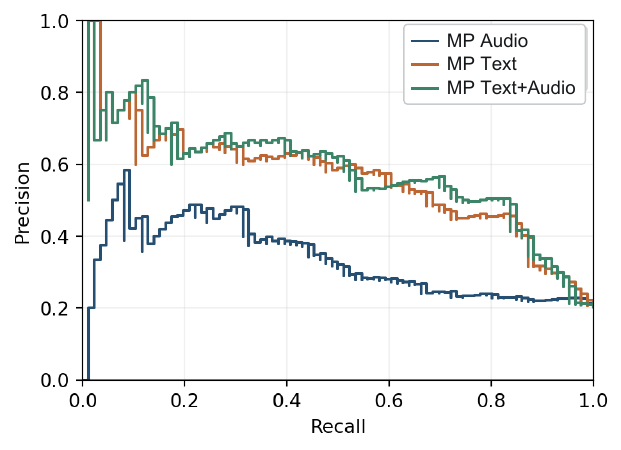}\par
\small (a) Mental-Perceiver: audio, text, and both
\end{minipage}\hfill
\begin{minipage}[t]{.49\textwidth}\centering
\includegraphics[width=.94\linewidth]{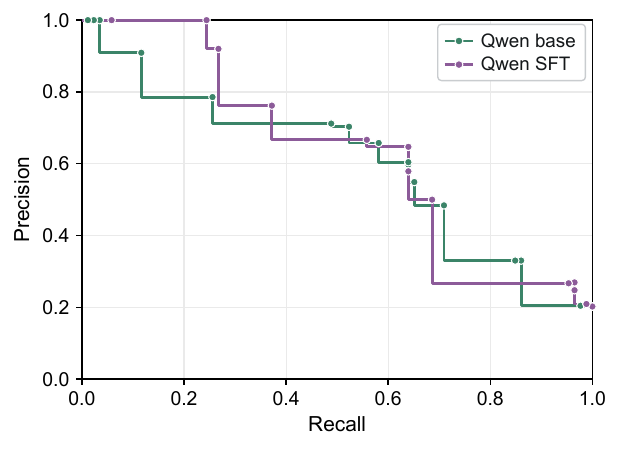}\par
\small (b) Qwen: transcript-based degree scores
\end{minipage}
\par\smallskip
\begin{minipage}[t]{.49\textwidth}\centering
\includegraphics[width=.94\linewidth]{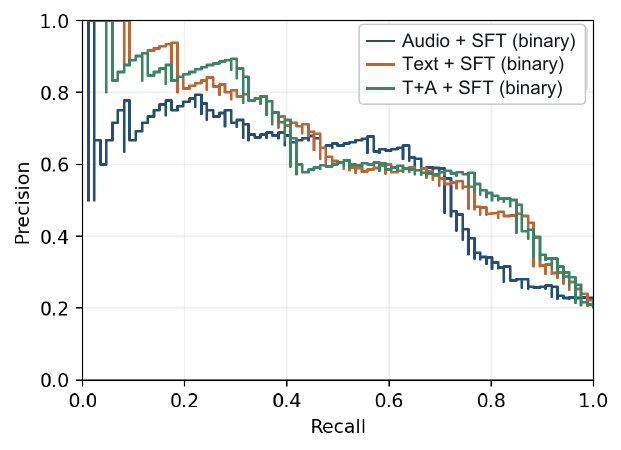}\par
\small (c) Fusion using LLM native binary outputs
\end{minipage}\hfill
\begin{minipage}[t]{.49\textwidth}\centering
\includegraphics[width=.94\linewidth]{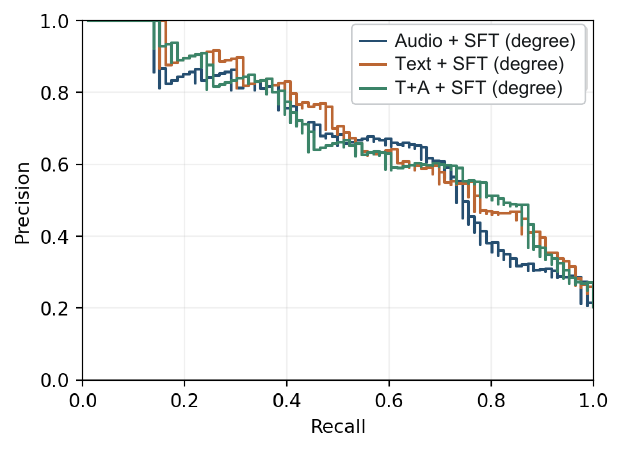}\par
\small (d) Fusion using LLM degree scores
\end{minipage}
\par\smallskip
\begin{minipage}{\linewidth}
\raggedright\small\textit{Note.} Four groups of participant-level PR curves from archived test predictions. Markers in panel (b) show observed thresholds. The steps connect these points without splitting tied scores. Degree and native-binary in (c)--(d) refer to the \emph{input from the LLM branch}; each LR fusion still yields a continuous score. These figures are descriptive and may use a slightly different score freeze from the previously significance-tested main table.
\end{minipage}
\end{figure}

\begin{spacing}{1.08}
\subsection{A Plateau Caused by Tied LLM Scores}
The fine-tuned Qwen model produces only 13 distinct degree values. In particular, 189 participants (23 positive, 166 negative) receive degree .15. Lowering the threshold across this block increases recall from .686 to .953 without offering intermediate operating points. Consequently, the maximum observed precision for minimum recall of .7, .8, and .9 is the same (.2695), obtained at threshold .10. This is a property of the ranking resolution, not an implementation error.

\end{spacing}
\FloatBarrier

\section{Exploratory Interview Vocabulary}\label{app:vocab}
\begin{figure}[htbp]
\caption{Frequent Expressions in Interview Transcripts}
\label{fig:wordcloud}
\centering
\includegraphics[width=.97\textwidth]{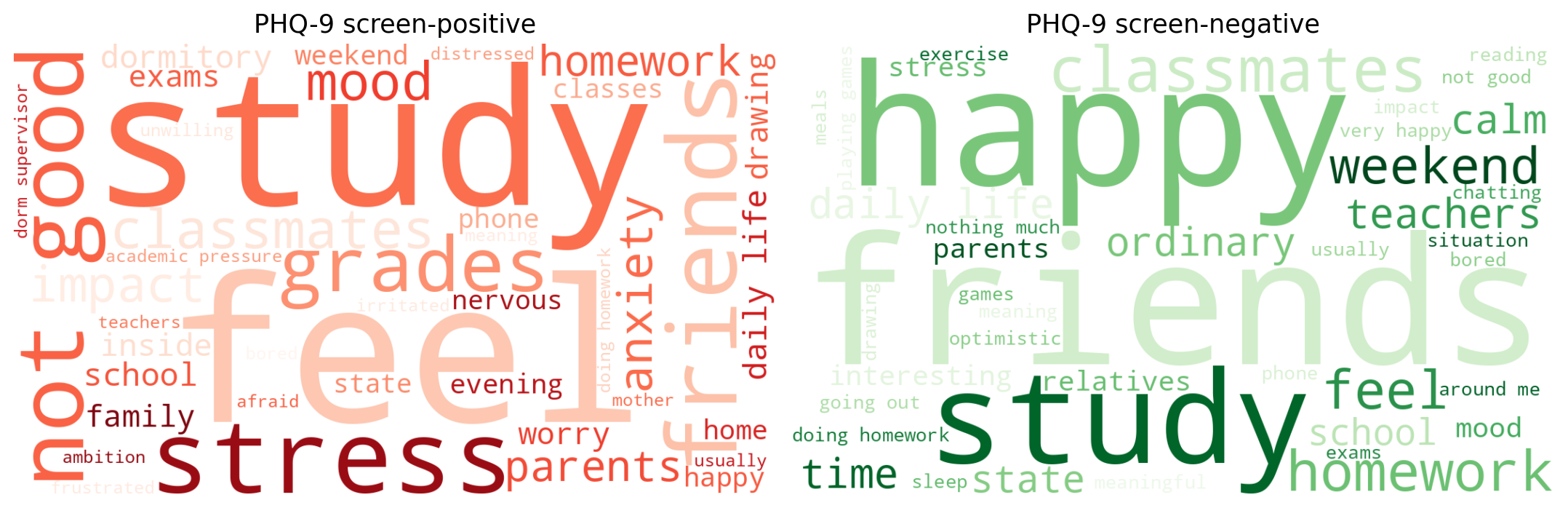}
\par\smallskip
\begin{minipage}{\linewidth}
\raggedright\small\textit{Note.} English rendering of frequent expressions in speech-recognized answers for positive (left) and negative (right) PHQ-9 screening groups. The font size uses the relative TF-IDF importance of source expressions, with translated labels; these are illustrative associations, not individual-feature effect sizes. Expressions such as \emph{study}, \emph{friends}, and \emph{feel} occur in both groups.
\end{minipage}
\end{figure}

\FloatBarrier

\end{document}